\documentclass[runningheads]{llncs}

\usepackage[T1]{fontenc}
\usepackage{graphicx}
\usepackage{booktabs}
\usepackage{multirow}
\usepackage{amsmath,amssymb}
\usepackage{xcolor}
\usepackage{url}
\usepackage{microtype}
\usepackage{placeins}
\usepackage{float}
\providecommand{\bestmetric}[1]{%
  \textcolor{red}{\textbf{#1}}%
}
\providecommand{\layerresult}[3]{%
  \shortstack[c]{(#1, #2,\\#3)}%
}
\renewcommand{\layerresult}[3]{\mbox{(#1, #2, #3)}}

\begin{document}

\title{Layer-Wise Analysis of SAM~2.1 Hiera-B+ Visual Encoder Representations for Flow-Based Anomaly Localization}

\titlerunning{Layer-Wise Analysis of SAM~2.1 for Anomaly Localization}

\author{Yingyi Chou\inst{1}\and
Shin-Jye Lee\inst{1} \and
Michał Woźniak\inst{2}\orcidID{0000-0003-0146-4205}} 
\institute{National Yang Ming Chiao Tung University, Hsinchu 300093, Taiwan\\
\email{\{yingyi.c, hero\}@nycu.edu.tw}
\and
Wroclaw University of Science and Technology, Wybrzeże Wyspiańskiego 27, 50-370 Wrocław, Poland\\
\email{michal.wozniak@pwr.edu.pl}}

\maketitle

\begin{abstract}
Accurate industrial anomaly localization is essential for automated inspection, where defective samples are often rare or unavailable during training. One-class methods address this setting by learning regular visual patterns from normal samples and assigning anomaly scores to test-time deviations. Many feature-based approaches rely on pretrained encoders, while normalizing flows estimate the likelihoods of their extracted representations. Prior layer-selection studies have mainly considered ImageNet-pretrained CNNs and architectures with predefined intermediate feature sets. Meanwhile, SAM-based anomaly methods have largely emphasized prompts, masks, or adaptation rather than block-level representation selection for flow-based density modeling. Consequently, layer selection for the segmentation-pretrained, staged SAM~2.1 Hiera-B+ visual encoder remains insufficiently characterized. We present SAM-flow, which keeps the visual encoder frozen and assigns an independently parameterized, position-conditioned normalizing-flow decoder to each selected output. Under a common MVTec AD protocol, we compare dense, depth-spaced, stage-end, final-embedding-only, individual-output, and leave-one-output-out configurations in terms of Image AUROC, Pixel AUROC, AUPRO, and the number of trainable decoder parameters. The depth-spaced four-output configuration O4, comprising $\{L_1,L_6,L_{12},L_{18}\}$, emerges as the preferred performance--cost configuration: it attains the highest AUPRO of 93.38\% and remains within 0.13 percentage points of All-layer in Image AUROC and 0.11 points in Pixel AUROC while requiring 84\% fewer decoder branches and 88.2\% fewer trainable decoder parameters.  No independently evaluated Hiera block output records a higher value than O4 in any of the three metrics, and omitting any of O4's four outputs lowers overall AUPRO and Pixel AUROC, supporting their conditional complementarity for localization.

\keywords{Industrial anomaly localization \and SAM~2.1 \and Normalizing
flows \and Layer selection \and Hiera}
\end{abstract}

\section{Introduction}
\label{sec:introduction}

In the one-class industrial anomaly detection and localization setting, a
model learns regular visual patterns from normal training samples and treats
test-time feature deviations from those patterns as anomalies while spatially
localizing the corresponding regions. In likelihood-based approaches, the
likelihoods of the extracted features under the learned normal-feature
distribution are estimated and converted into anomaly scores, enabling the
model to detect and localize unseen defects without enumerating their types in
advance. Pretrained embeddings therefore underpin many feature-based anomaly
detection methods, including ResNet backbones~\cite{resnet} pretrained on
ImageNet~\cite{imagenet}, as employed by PaDiM and
PatchCore~\cite{padim,patchcore}, and SAM trained on
SA-1B~\cite{sam}. SAM's pretrained visual knowledge has also been leveraged
for industrial anomaly detection by SAIC~\cite{saic} and
SPT~\cite{sptsam}.

Normalizing flows provide one way to estimate these feature likelihoods by
learning invertible transformations from features extracted by pretrained
encoders to a tractable base distribution~\cite{differnet,cflow,fastflow}.
Other methods extend this paradigm through cross-scale interaction,
multiscale aggregation, self-supervised objectives based on synthesized
anomalies, or contrastive objectives with outlier
exposure~\cite{csflow,msflow,ssnf,flowclas}. Although these advances
primarily concern density modeling, feature interaction, or training
objectives, performance also depends on which encoder representations are
supplied to the flow models. Prior analyses show that anomaly-detection
performance is sensitive to the feature extractor, pretraining protocol, and
intermediate layer~\cite{patchcore,heckler2023features}. Related studies
propose validation- or category-dependent layer-selection
strategies~\cite{heckler2024selection,fopadim}. However, these studies do not
examine layer-wise output selection from a segmentation-pretrained, staged
Hiera encoder in which each selected layer output is paired with an
independently parameterized conditional flow decoder.

Selecting representations from the segmentation-pretrained SAM~2.1 Hiera-B+
visual encoder~\cite{sam2} for flow-based density modeling remains
insufficiently characterized. This paper therefore presents SAM-flow, which
employs the frozen visual encoder without its prompt encoder or mask decoder
and assigns an independently parameterized conditional flow decoder to every
selected output. Because Hiera's 24 blocks are unevenly distributed across
four stages, layer selection affects both the representations supplied to the
flow model and the decoder computational cost.

This study examines whether a sparse depth-spaced selection can retain the
detection and localization performance of All-layer and investigates different
layer-selection strategies. These analyses are conducted under a consistent
experimental protocol.

The contributions of this study are summarized as follows:

\begin{itemize}
    \item We characterize how anomaly-detection and localization effectiveness
    varies across the 24 Hiera block outputs, with particular attention to
    representation variability within the long third stage.

    \item We quantify what is gained and lost when dense output selection is
    replaced by depth-spaced or stage-end selection.

    \item We examine how each selected output affects the combined result through individual-output and leave-one-output-out diagnostics. Omitting any selected output lowers overall AUPRO and Pixel AUROC, supporting conditional complementarity among the four depth-spaced outputs for localization.
\end{itemize}

\section{Related Work}
\label{sec:related}

\subsection{Normalizing Flows in Anomaly Detection}

Feature-based anomaly localization models regular visual patterns through
pretrained representations. PaDiM~\cite{padim} fits multivariate Gaussian
distributions to local embeddings, whereas PatchCore~\cite{patchcore}
compares test patches with a coreset of nominal features. Normalizing-flow
methods instead estimate feature likelihoods through invertible mappings to
tractable latent distributions. DifferNet~\cite{differnet} estimates the
density of convolutional features, CFlow-AD~\cite{cflow} assigns conditional
flow decoders to multi-scale encoder outputs, and FastFlow~\cite{fastflow}
accommodates both convolutional and transformer features. CS-Flow~\cite{csflow}
models cross-scale interaction, while MSFlow~\cite{msflow} combines parallel
flows and aggregation. Related objectives incorporate synthesized or exposed
anomalies~\cite{ssnf,flowclas}. Although these methods advance density
modeling, feature interaction, aggregation, and training objectives, they
generally accept a predefined set of encoder outputs rather than establish
which internal layers of a staged encoder should feed parameterized flow decoders independently.

\subsection{Pretrained Visual Models as Feature Extractors}

Pretrained visual encoders, ranging from ImageNet-pretrained CNNs to large
foundation models, increasingly provide transferable representations for
anomaly detection. ImageNet-pretrained features support methods such as
PaDiM~\cite{padim} and PatchCore~\cite{patchcore}, whereas AnomalyDINO and
Dinomaly transfer representations from large self-supervised visual
models~\cite{anomalydino,dinomaly}. These approaches demonstrate that anomaly
models can characterize regular visual patterns from pretrained feature
spaces without training the encoder jointly with the downstream detector.

SAM~\cite{sam} introduced promptable segmentation through an image encoder,
a prompt encoder, and a mask decoder. SAM~2~\cite{sam2} extended this framework
to images and videos and adopted the hierarchical Hiera image
encoder~\cite{hiera}. In industrial anomaly detection, SAIC~\cite{saic}
transfers SAM-derived visual knowledge through embedding distillation, while
SPT~\cite{sptsam} adapts SAM through self-perception tuning. These studies
demonstrate the value of segmentation-pretrained representations, but they do
not examine how layer-wise outputs from the frozen SAM~2.1 Hiera-B+ visual
encoder should be paired with conditional flow decoders.

\subsection{Intermediate-Layer Selection for Anomaly Detection}

PatchCore's feature-hierarchy ablation~\cite{patchcore} shows that layer
selection affects anomaly detection and localization. Earlier representations
retain finer spatial resolution and localized information but provide less
context, whereas deeper representations increase context at reduced
resolution and reflect the ImageNet classification objective more strongly.
PatchCore consequently combines intermediate levels rather than relying only
on the deepest representation. Heckler et al.~\cite{heckler2023features} compare feature extractors,
pretraining protocols, and intermediate layers, showing that performance is
sensitive to the selected feature space and that one well-chosen layer can
outperform more expensive feature ensembles. Subsequent strategies select a
single layer from synthetic validation defects~\cite{heckler2024selection} or
search category-dependent layer combinations~\cite{fopadim}. These findings
show that neither a single layer nor a multi-layer set is universally optimal. Existing selection studies primarily concern ImageNet-pretrained CNNs or
detector designs different from conditional flows. They therefore motivate,
but do not resolve, layer selection for a segmentation-pretrained, staged
Hiera encoder in which every selected output is paired with an independently
parameterized flow decoder. The present study addresses this gap by comparing
dense fusion, depth-spaced selection, stage-end selection, and independently
trained single-layer models under a common protocol.

\section{Method}
\label{sec:method}

\subsection{Frozen SAM~2.1 Hiera-B+ Visual Encoder}

\begin{figure}[!ht]
\centering
\includegraphics[width=\textwidth]
{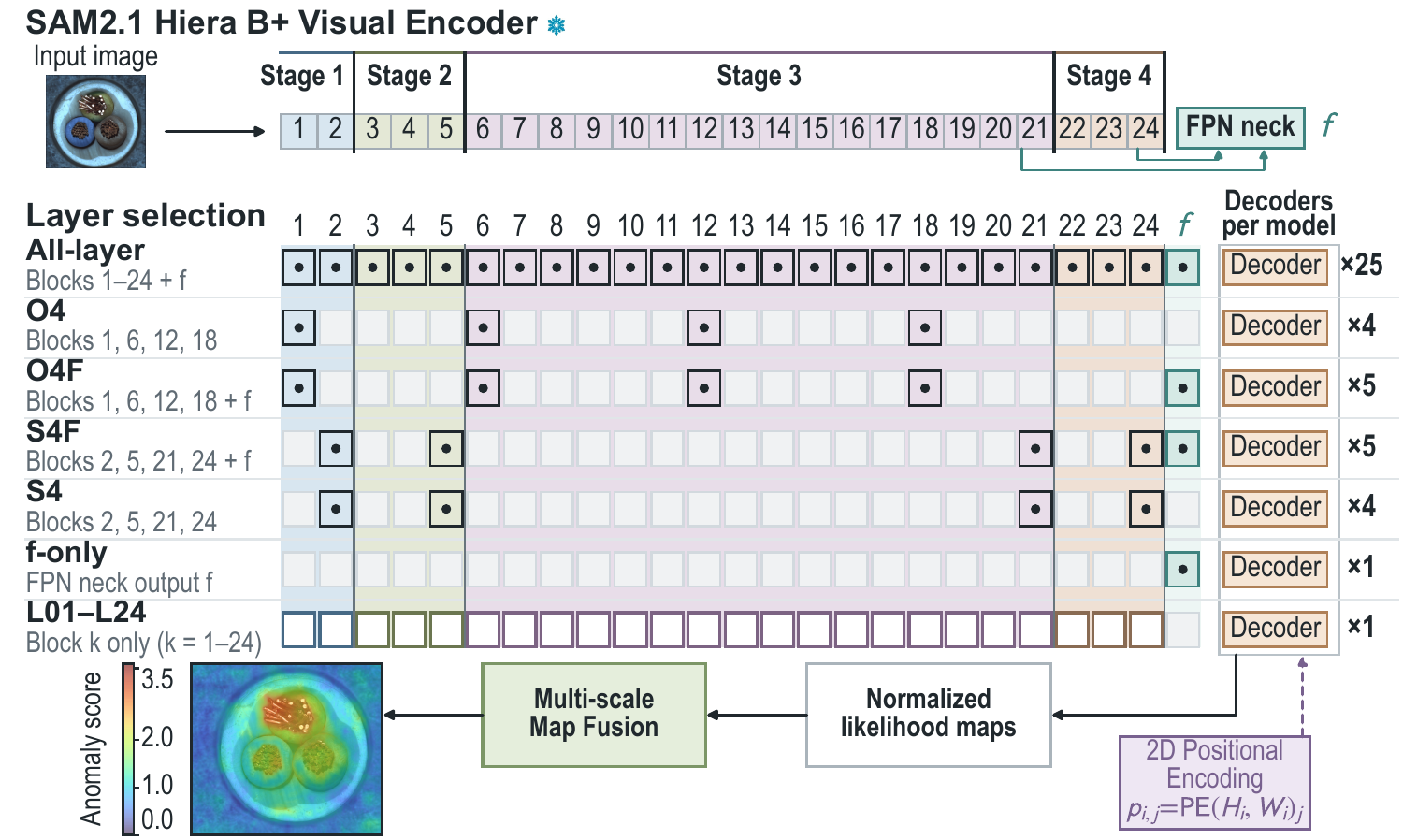}
\caption{\textbf{SAM-flow experimental framework for SAM~2.1 Hiera-B+
layer-output selection.}
Each selected encoder output feeds an independently parameterized conditional
normalizing-flow decoder, with the positional-encoding branch providing
two-dimensional positional conditioning. This framework examines whether the
pretrained SAM~2.1 Hiera-B+ visual encoder can serve solely as a frozen
feature extractor for anomaly localization.}
\label{fig:layer_selection_framework}
\end{figure}

As summarized in Fig.~\ref{fig:layer_selection_framework}, the analysis
employs the Hiera-B+ image encoder from the official SAM~2.1 checkpoint,
initialized from MAE pretraining and subsequently optimized within the SAM~2
promptable segmentation framework~\cite{sam2}. Its Hiera
architecture~\cite{hiera} contains 24 transformer blocks arranged in four
stages with depths $(2,3,16,3)$. We denote the output of the $i$-th Hiera
block by $L_i$, where $i\in\{1,\ldots,24\}$. The four stages have channel
dimensions $[112,224,448,896]$ and attention-head counts $[2,4,8,16]$,
respectively. At the transitions to Stages~2--4, whose first blocks produce
$L_3$, $L_6$, and $L_{22}$ under our one-based notation, Hiera spatially
downsamples the query and skip-connection paths by $2\times2$ max pooling,
while doubling the channel dimension and number of attention heads. For the
$256\times256$ inputs employed in this study, Stages~1--4 consequently
produce feature maps of $112\times64\times64$, $224\times32\times32$,
$448\times16\times16$, and $896\times8\times8$, respectively, in
channel--height--width order. Their stage-end representations are therefore
$\{L_2,L_5,L_{21},L_{24}\}$.

Earlier stages provide higher-resolution outputs with fewer channels, whereas
later stages provide wider representations on coarser spatial grids. Stage~3
contains 16 of the 24 blocks and therefore accounts for most of the encoder
depth. In the official implementation, global-attention blocks are specified
at zero-based indices $\{12,16,20\}$; under our one-based notation, their
layer outputs are $\{L_{13},L_{17},L_{21}\}$~\cite{sam2}. Stage~4 produces
the deepest Hiera outputs on an $8\times8$ grid. This imbalance in stage depth
and spatial resolution motivates examining individual layer outputs instead
of assuming that stage membership or network depth alone determines their
utility for anomaly localization.

We further distinguish the last Hiera layer output $L_{24}$ from the final
image embedding $f$. The former is the Stage-4 output with shape
$896\times8\times8$, whereas the latter is produced by the FPN, which
projects and fuses the stride-16 Stage-3 representation with the upsampled
stride-32 Stage-4 representation. For a $256\times256$ input, the resulting
embedding $f$ has shape $256\times16\times16$ and is returned as
\texttt{vision\_features}. Thus, $f$ is an FPN-fused representation rather
than an additional Hiera block output and is assessed separately from
$L_1$--$L_{24}$. Throughout the experiments, the Hiera encoder and FPN
remain in evaluation mode and are executed without gradient computation; the
prompt encoder, memory modules, and mask decoder are not executed. Forward
hooks collect and detach the selected $L_i$ tensors, which the decoder
formulation below denotes by
$F_i\in\mathbb{R}^{C_i\times H_i\times W_i}$; analogously, $F_f=f$ for the
final image embedding.

\subsection{Normalizing Flow Decoder}

With the frozen SAM~2.1 Hiera-B+ visual encoder serving as the feature
extractor, conditional normalizing-flow decoders act as probabilistic feature
descriptors for the selected representations. Let
$r\in\{1,\ldots,24,f\}$ identify a selected output, where $f$ is the output
of the final embedding. Let $F_r\in\mathbb{R}^{C_r\times H_r\times W_r}$
denote the corresponding feature map. Each spatial location yields a feature
vector $z_{r,j}\in\mathbb{R}^{C_r}$ and is accompanied by a fixed
128-dimensional two-dimensional sinusoidal positional encoding $c_{r,j}$.
An independently parameterized decoder $g_{\theta_r}$ is assigned to each
selected output. Following CFlow-AD~\cite{cflow}, each decoder contains eight
conditional affine coupling blocks with a clamping coefficient of 1.9.

Let $u_{r,j}=g_{\theta_r}(z_{r,j};c_{r,j})$ and let $J_{r,j}$ denote the
Jacobian of this transformation with respect to $z_{r,j}$. Under a standard
Gaussian latent distribution, the conditional log-likelihood is

\begin{equation}
\log p_{\theta_r}(z_{r,j}\mid c_{r,j})
=
-\frac{1}{2}
\left(
\lVert u_{r,j}\rVert_2^2+C_r\log(2\pi)
\right)
+
\log\left|\det J_{r,j}\right|.
\label{eq:conditional_flow_likelihood}
\end{equation}

Only the flow decoders are optimized on normal training samples. The
implementation normalizes each log-likelihood by $C_r$ before applying the
negative log-sigmoid objective. 
During inference, following CFLOW-AD~\cite{cflow}, each branch's per-dimension log-likelihood map is shifted by its maximum over the test images of the category, exponentiated, bilinearly upsampled to $256\times256$, and summed with equal weights. The inverted sum forms the anomaly map. All layer-selection strategies retain the same decoder design, positional conditioning, and training protocol. Only the selected outputs and their corresponding decoder branches change.

\subsection{Layer-Wise Diagnostic Design}

Feature-based anomaly-localization methods such as PaDiM, PatchCore, and
CFlow-AD employ intermediate-stage feature maps
~\cite{padim,patchcore,cflow}. In ResNet-family encoders such as
WideResNet-50-2, each commonly referenced layer denotes a residual stage
rather than a single block. For example, \texttt{layer1} contains three
Bottleneck blocks. In PatchCore, the feature map extracted from a selected
ResNet layer is emitted by the final Bottleneck block of the corresponding
stage~\cite{patchcore}. The four stages \texttt{layer1}--\texttt{layer4} of
WideResNet-50-2 contain 3, 4, 6, and 3 Bottleneck blocks, respectively
~\cite{resnet}. By comparison, the four stages of the SAM~2.1 Hiera-B+
visual encoder contain 2, 3, 16, and 3 Hiera blocks, respectively, for a
total of 24 blocks~\cite{hiera,sam2}. Within each stage, the block outputs
share the same tensor shape. Accordingly, the present analysis operates at
block-output granularity. To align with the layer-selection terminology
adopted in prior anomaly-localization studies, we refer to $L_i$ as the
output of layer~$i$, while reserving \emph{block} for the Hiera architectural
unit that produces it.

Table~\ref{tab:hiera_stage_structure} summarizes the four Hiera stages and
their corresponding layer outputs, spatial grids, and channel dimensions
~\cite{hiera,sam2}.

\begin{table}[h]
\centering
\caption{\textbf{Four-stage structure of the SAM~2.1 Hiera-B+ visual encoder.}}
\label{tab:hiera_stage_structure}
\small
\setlength{\tabcolsep}{5pt}
\begin{tabular}{@{}cccc@{}}
\toprule
Stage & Layer outputs & Grid at $256\times256$ & Channels \\
\midrule
1 & $L_1$--$L_2$ & $64\times64$ (stride 4) & 112 \\
2 & $L_3$--$L_5$ & $32\times32$ (stride 8) & 224 \\
3 & $L_6$--$L_{21}$ & $16\times16$ (stride 16) & 448 \\
4 & $L_{22}$--$L_{24}$ & $8\times8$ (stride 32) & 896 \\
\bottomrule
\end{tabular}
\end{table}

Earlier Hiera layer outputs retain finer spatial grids, whereas deeper
outputs pass through successive stage transitions with lower spatial
resolutions and wider channel dimensions. Block outputs within the same
stage share the same spatial resolution and tensor shape, but their
representations may continue to evolve with depth. They are therefore not
assumed to be interchangeable. This distinction is particularly relevant
to Stage~3, which contains 16 blocks with the same output shape. The shared
shape within each stage motivates selecting one stage-end output per stage,
but it does not establish that the remaining outputs within that stage are
redundant.

Let $\mathcal{S}_{X}$ denote the encoder outputs selected by strategy $X$.
The following diagnostic strategies are formally defined as

\begin{equation}
\begin{aligned}
\mathcal{S}_{\text{All-layer}}
    &= \{L_1,L_2,\ldots,L_{24},f\},\\
\mathcal{S}_{\mathrm{O4F}}
    &= \{L_1,L_6,L_{12},L_{18},f\},\\
\mathcal{S}_{\mathrm{O4}}
    &= \{L_1,L_6,L_{12},L_{18}\},\\
\mathcal{S}_{\mathrm{S4F}}
    &= \{L_2,L_5,L_{21},L_{24},f\},\\
\mathcal{S}_{\mathrm{S4}}
    &= \{L_2,L_5,L_{21},L_{24}\},\\
\mathcal{S}_{\mathrm{L}i}
    &= \{L_i\},\qquad i\in\{1,\ldots,24\},\\
\mathcal{S}_{f\text{-only}}
    &= \{f\}.
\end{aligned}
\label{eq:layer_selection_configurations}
\end{equation}

\paragraph{Layer-selection strategies.}
As illustrated in Fig.~\ref{fig:layer_selection_framework}, this study
examines seven layer-selection strategies. All-layer, denoting the
configuration containing all available layer outputs, combines
$L_1$--$L_{24}$ with the final image embedding $f$. O4, short for the four-output selection, selects four approximately depth-spaced Hiera
layer outputs. O4F, denoting the depth-spaced four-output selection with the final image embedding, augments O4 with $f$. S4, denoting the Stage-aligned Four-output selection,
selects the four Hiera stage-end outputs. S4F, denoting the Stage-aligned
Four-output selection with the Final image embedding, augments S4 with $f$.
L01--L24, denoting the individual Layer-output configurations from $L_1$
through $L_{24}$, comprises 24 independently trained configurations, each
receiving one Hiera layer output. The $f$-only diagnostic supplies
only the final image embedding $f$ to one conditional flow decoder. All configurations retain the same frozen
checkpoint, decoder design, and training protocol; only the selected outputs
and corresponding decoder branches change.

\paragraph{Research questions.}
To examine how encoder-output selection affects anomaly localization, the
analysis is organized around three primary research questions.

\noindent\textbf{RQ1: Depth-spaced sparse or All-layer?}
Can the four-decoder O4 configuration approximate the detection and
localization performance of the 25-decoder All-layer configuration at lower
decoder computational cost?

\noindent\textbf{RQ2: Depth-spaced or stage-aligned sparse configurations?}
How does O4, which selects four approximately depth-spaced Hiera block
outputs without $f$, compare with the stage-aligned S4 configuration, and
how does O4F compare with S4F? O4 and S4 each contain four selected Hiera
block outputs paired with four flow decoders, whereas O4F and S4F augment
their corresponding configurations with the final image embedding $f$ and
employ five flow decoders. These matched pairs compare depth-spaced and
stage-aligned selection under the same presence or absence of $f$.

\noindent\textbf{RQ3: Do the O4 outputs provide complementary information?}
How does omitting each output from
$\{L_1,L_6,L_{12},L_{18}\}$ affect the AUPRO, Image AUROC, and Pixel AUROC
of O4, and how does complete O4 compare with the strongest independently
trained configuration receiving one layer output in the same three metrics?
The removal comparisons measure the conditional contribution of each selected
output, while the strongest individual configuration is identified separately
for each reported metric after observing the test results. These comparisons
are treated as diagnostic observations rather than selection rules assumed to
generalize to unseen datasets.


\section{Experiments}
\label{sec:experiments}

\subsection{Experimental Setup}
\label{sec:experimental_setup}

\noindent \emph{\textbf{Dataset.}}
All experiments are conducted on MVTec AD~\cite{mvtec}, which contains
5,354 high-resolution color images across 15 industrial classes,
comprising five texture classes and ten object classes. The official split
contains 3,629 training images and 1,725 test images, with native resolutions
ranging from $700\times700$ to $1024\times1024$ pixels. Pixel-accurate
annotations support the localization evaluation. The official class and
split organization is retained throughout all experiments.

\noindent \emph{\textbf{Evaluation metrics}}. We report Image AUROC, Pixel AUROC, and AUPRO as percentages, averaged across the 15 classes. Image AUROC measures detection performance, using the maximum score across each predicted anomaly map as the image-level score. Pixel AUROC measures localization over all test pixels. AUPRO averages the overlap with each connected ground-truth region, so it is less dominated by large defects than Pixel AUROC; it is computed over 1,000 thresholds, and the area up to an FPR of 0.30 is rescaled to $[0,1]$.

\noindent \emph{\textbf{Implementation details.}}
Experiments were conducted on an NVIDIA RTX PRO 6000 Blackwell GPU with
96~GB of memory. The official SAM~2.1 Hiera-B+ visual encoder remains frozen
in evaluation mode, and only the conditional normalizing-flow decoders are
optimized. Training images undergo Lanczos resizing, random rotation within
$\pm5^{\circ}$, center cropping to $256\times256$, tensor conversion, and
ImageNet normalization. Test images follow the same pipeline without random
rotation, while masks undergo nearest-neighbor resizing and center cropping.

Each configuration is trained for 200 epochs with a batch size of 8, and
final-epoch results are reported unless otherwise stated. Adam optimization
starts at $10^{-4}$ without weight decay, followed by a two-epoch warm-up and
cosine learning-rate decay. All-layer, O4, O4F, S4, S4F, $f$-only, the L01--L24 configurations, and the O4 removal variants are evaluated at seed~0 under the same data and optimization protocol.

\subsection{Layer-Selection Performance and Cost Trade-offs}

The performance of the SAM-flow architecture under different layer-selection
strategies is reported in Table~\ref{tab:layer-selection-comparison}.
All-layer, O4, O4F, S4, S4F, and $f$-only are the layer-selection strategies
defined in Eq.~\ref{eq:layer_selection_configurations}. Under the SAM-flow structure, each selected encoder output is paired with a dedicated flow decoder whose input dimension matches
the channel dimension of that output. Because all strategies share the same
frozen encoder and optimize only their flow decoders, differences in training
cost arise primarily from the number and dimensions of the decoder branches.
The table therefore reports the number of decoder branches and their trainable
parameters. Nevertheless, the
decoder branches do not account for the entire computational cost. The forward
pass through the shared frozen encoder and the subsequent aggregation of the
decoder outputs also contribute to the total end-to-end computation.

\begin{table}[!t]
\centering
\caption{\textbf{Layer-selection comparison on MVTec AD.}
Each class and aggregate row reports (AUPRO, Image AUROC, Pixel AUROC) in percent. Red marks the highest value for each metric in that row, including ties at two-decimal precision. The texture, object, and overall averages are unweighted means over their corresponding classes. O4 achieves the highest overall AUPRO and remains within 0.13 and 0.11 percentage points of All-layer in Image AUROC and Pixel AUROC, respectively. It also records higher overall averages than O4F, S4, and S4F across all three metrics while requiring 84\% fewer decoder branches and 88.2\% fewer trainable decoder parameters than All-layer. Although $f$-only requires one decoder with 2.11 million trainable parameters, its overall performance remains below that of the multi-output strategies.}
\label{tab:layer-selection-comparison}

\footnotesize
\setlength{\tabcolsep}{2.5pt}
\renewcommand{\arraystretch}{1.12}

\resizebox{\linewidth}{!}{%
\begin{tabular}{@{}lcccccc@{}}
\toprule
Class &
\shortstack{All-layer\\(25 outputs)} &
\shortstack{O4\\($1,6,12,18$)} &
\shortstack{O4F\\($1,6,12,18,f$)} &
\shortstack{S4\\($2,5,21,24$)} &
\shortstack{S4F\\($2,5,21,24,f$)} &
\shortstack{$f$-only\\($f$)} \\
\midrule

carpet &
\layerresult{96.52}{\bestmetric{100.00}}{99.21} &
\layerresult{97.03}{\bestmetric{100.00}}{\bestmetric{99.29}} &
\layerresult{96.90}{\bestmetric{100.00}}{99.27} &
\layerresult{\bestmetric{97.13}}{99.88}{99.20} &
\layerresult{96.87}{99.92}{99.19} &
\layerresult{93.81}{99.96}{98.52} \\

grid &
\layerresult{92.11}{98.33}{97.29} &
\layerresult{92.54}{98.66}{\bestmetric{97.52}} &
\layerresult{92.00}{98.75}{97.28} &
\layerresult{\bestmetric{92.77}}{93.07}{97.39} &
\layerresult{91.94}{95.57}{97.07} &
\layerresult{87.03}{\bestmetric{99.83}}{94.98} \\

leather &
\layerresult{98.80}{\bestmetric{100.00}}{99.67} &
\layerresult{99.11}{\bestmetric{100.00}}{\bestmetric{99.71}} &
\layerresult{99.06}{\bestmetric{100.00}}{99.70} &
\layerresult{\bestmetric{99.23}}{\bestmetric{100.00}}{\bestmetric{99.71}} &
\layerresult{99.15}{\bestmetric{100.00}}{99.70} &
\layerresult{97.53}{99.66}{99.32} \\

tile &
\layerresult{93.20}{\bestmetric{99.96}}{97.75} &
\layerresult{94.77}{99.46}{\bestmetric{98.46}} &
\layerresult{94.12}{99.71}{98.02} &
\layerresult{\bestmetric{95.19}}{99.57}{98.17} &
\layerresult{94.16}{99.75}{97.61} &
\layerresult{84.60}{99.24}{93.15} \\

wood &
\layerresult{94.97}{99.74}{97.76} &
\layerresult{95.94}{99.65}{98.00} &
\layerresult{95.70}{99.74}{98.02} &
\layerresult{\bestmetric{96.66}}{99.74}{\bestmetric{98.48}} &
\layerresult{96.07}{\bestmetric{99.82}}{98.36} &
\layerresult{89.50}{99.65}{96.74} \\

\textbf{Texture Average} &
\layerresult{95.12}{99.61}{98.33} &
\layerresult{95.88}{99.55}{\bestmetric{98.59}} &
\layerresult{95.55}{99.64}{98.46} &
\layerresult{\bestmetric{96.20}}{98.45}{\bestmetric{98.59}} &
\layerresult{95.64}{99.01}{98.38} &
\layerresult{90.49}{\bestmetric{99.67}}{96.54} \\

\midrule

bottle &
\layerresult{94.19}{\bestmetric{100.00}}{98.75} &
\layerresult{\bestmetric{95.60}}{\bestmetric{100.00}}{\bestmetric{99.02}} &
\layerresult{94.98}{\bestmetric{100.00}}{98.75} &
\layerresult{93.67}{\bestmetric{100.00}}{98.44} &
\layerresult{93.15}{\bestmetric{100.00}}{98.11} &
\layerresult{89.19}{99.68}{95.72} \\

cable &
\layerresult{\bestmetric{92.85}}{\bestmetric{85.19}}{\bestmetric{97.74}} &
\layerresult{87.39}{83.64}{96.56} &
\layerresult{88.08}{83.15}{96.72} &
\layerresult{86.70}{83.38}{96.25} &
\layerresult{87.19}{83.06}{96.43} &
\layerresult{71.42}{72.30}{91.23} \\

capsule &
\layerresult{93.16}{91.38}{\bestmetric{98.80}} &
\layerresult{\bestmetric{94.38}}{\bestmetric{92.10}}{98.58} &
\layerresult{93.59}{88.63}{98.54} &
\layerresult{93.52}{84.80}{98.31} &
\layerresult{92.78}{79.30}{98.30} &
\layerresult{85.03}{70.36}{97.39} \\

hazelnut &
\layerresult{96.91}{99.46}{\bestmetric{99.07}} &
\layerresult{\bestmetric{97.80}}{\bestmetric{99.71}}{99.01} &
\layerresult{96.83}{98.79}{98.83} &
\layerresult{97.01}{98.39}{98.93} &
\layerresult{95.22}{96.86}{98.68} &
\layerresult{81.25}{84.71}{96.27} \\

metal\_nut &
\layerresult{93.93}{99.46}{98.26} &
\layerresult{\bestmetric{95.38}}{\bestmetric{99.85}}{\bestmetric{98.54}} &
\layerresult{93.65}{99.41}{97.73} &
\layerresult{93.97}{99.41}{98.19} &
\layerresult{91.61}{98.53}{97.01} &
\layerresult{75.35}{95.99}{83.76} \\

pill &
\layerresult{96.39}{94.33}{98.32} &
\layerresult{\bestmetric{97.08}}{\bestmetric{94.93}}{\bestmetric{98.43}} &
\layerresult{96.40}{91.33}{97.85} &
\layerresult{96.40}{88.24}{97.75} &
\layerresult{95.42}{86.28}{96.91} &
\layerresult{84.96}{83.74}{87.90} \\

screw &
\layerresult{90.84}{\bestmetric{70.03}}{97.81} &
\layerresult{\bestmetric{91.30}}{68.23}{\bestmetric{97.88}} &
\layerresult{90.58}{66.63}{97.66} &
\layerresult{90.74}{58.64}{97.60} &
\layerresult{89.84}{53.95}{97.34} &
\layerresult{79.55}{45.54}{94.36} \\

toothbrush &
\layerresult{92.21}{88.33}{99.03} &
\layerresult{\bestmetric{93.97}}{\bestmetric{91.39}}{\bestmetric{99.21}} &
\layerresult{92.49}{90.00}{99.01} &
\layerresult{91.99}{87.78}{98.85} &
\layerresult{90.16}{87.78}{98.58} &
\layerresult{75.23}{86.67}{96.26} \\

transistor &
\layerresult{\bestmetric{78.18}}{85.83}{\bestmetric{94.18}} &
\layerresult{73.99}{85.33}{90.91} &
\layerresult{73.88}{80.79}{90.98} &
\layerresult{72.84}{\bestmetric{86.25}}{89.45} &
\layerresult{72.25}{82.13}{89.62} &
\layerresult{60.23}{72.75}{87.12} \\

zipper &
\layerresult{91.79}{\bestmetric{92.99}}{97.63} &
\layerresult{\bestmetric{94.43}}{90.07}{\bestmetric{98.45}} &
\layerresult{91.99}{87.39}{97.59} &
\layerresult{87.87}{90.31}{96.15} &
\layerresult{85.82}{87.82}{95.21} &
\layerresult{74.62}{82.41}{89.85} \\

\textbf{Object Average} &
\layerresult{92.05}{\bestmetric{90.70}}{\bestmetric{97.96}} &
\layerresult{\bestmetric{92.13}}{90.53}{97.66} &
\layerresult{91.25}{88.61}{97.36} &
\layerresult{90.47}{87.72}{96.99} &
\layerresult{89.34}{85.57}{96.62} &
\layerresult{77.68}{79.42}{91.99} \\

\midrule

\textbf{Average} &
\layerresult{93.07}{\bestmetric{93.67}}{\bestmetric{98.08}} &
\layerresult{\bestmetric{93.38}}{93.54}{97.97} &
\layerresult{92.68}{92.29}{97.73} &
\layerresult{92.38}{91.30}{97.52} &
\layerresult{91.44}{90.05}{97.21} &
\layerresult{81.95}{86.17}{93.50} \\

\midrule

Decoder branches &
25 &
4 &
5 &
4 &
5 &
1 \\

\shortstack[l]{Trainable decoder\\parameters (M)} &
122.38 &
14.44 &
16.55 &
20.79 &
22.89 &
2.11 \\

\bottomrule
\end{tabular}%
}
\end{table}

\noindent \emph{\textbf{Aggregate performance and RQ1.}}
In the comparison between O4 and All-layer reported in
Table~\ref{tab:layer-selection-comparison}, All-layer obtains the highest
average Image AUROC and Pixel AUROC, reaching 93.67\% and 98.08\%,
respectively, whereas O4 obtains the highest average AUPRO of 93.38\%.
Relative to All-layer, O4 is lower by 0.13 percentage points in Image AUROC
and 0.11 points in Pixel AUROC, while its AUPRO is higher by 0.31 points.
O4 therefore closely retains the detection and localization performance of
All-layer while requiring 84\% fewer decoder branches and 88.2\% fewer
trainable decoder parameters. These results answer RQ1 and show that no
configuration dominates every aggregate metric: O4 leads in AUPRO, whereas
All-layer leads in Image AUROC and Pixel AUROC.

\noindent \emph{\textbf{Depth-Spaced versus Stage-End Selection and RQ2.}}
RQ2 compares depth-spaced O4 with stage-aligned S4. Both configurations
exclude $f$ and contain four Hiera block outputs paired with four flow
decoders, providing a closely matched comparison of the two selection
strategies. O4 reaches 93.38\% AUPRO, 93.54\% Image AUROC, and 97.97\%
Pixel AUROC, exceeding S4 by 1.00, 2.24, and 0.45 percentage points,
respectively. As supplementary evidence, O4F reaches 92.68\% AUPRO,
92.29\% Image AUROC, and 97.73\% Pixel AUROC, exceeding S4F by 1.24,
2.24, and 0.52 points. Moreover, augmenting either O4 or S4 with $f$ does
not improve any of the three dataset-level average metrics. Alongside these
higher averages, O4 requires 14.44 million trainable decoder parameters,
30.5\% fewer than the 20.79 million required by S4; O4F requires
16.55 million, 27.7\% fewer than the 22.89 million required by S4F.

This difference may reflect the strongly imbalanced depths of the Hiera
stages. Stage~3 contains 16 of the encoder's 24 blocks; the stage-aligned
strategies represent this 16-block stage only through the features emitted by
its final block, $L_{21}$. Although the outputs within Stage~3 share the same
spatial resolution, successive pretrained blocks continue to transform their
representations, allowing segmentation-oriented information to evolve across
block depth. In contrast, O4 samples $L_1$, $L_6$, $L_{12}$, and $L_{18}$ at
approximately six-block intervals across the encoder depth. This broader
coverage may explain the higher dataset-level averages achieved by O4.
In addition, S4 and S4F include two early-stage outputs, $L_2$ and $L_5$.
Their relatively large spatial feature maps require the corresponding flow
decoders to process more spatial feature vectors, thereby increasing decoder
computational cost. Accordingly, RQ2 is answered within the examined
configurations: depth-spaced O4 records higher dataset-level averages than
stage-aligned S4 across all three metrics.

\subsection{Diagnostic Performance of Individual Hiera Block Outputs}
\label{sec:individual_layer_outputs}

\begin{figure}[!t]
\centering
\includegraphics[
    width=\linewidth,
    height=0.52\textheight,
    keepaspectratio
]{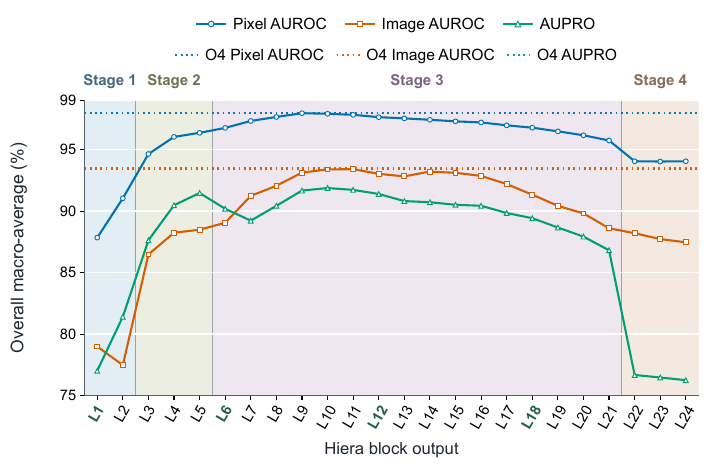}
\caption{\textbf{Layer-wise performance of individual SAM~2.1 Hiera-B+ outputs on MVTec AD.} Solid curves report the 15-class average performance of the independently adopted
outputs $L_1$--$L_{24}$, while horizontal dotted lines report the aggregate O4 performance obtained from $\{L_1,L_6,L_{12},L_{18}\}$. Background shading denotes the four architectural stages of the Hiera encoder. Although the strongest output shifts across metrics, O4 matches or exceeds the corresponding metric-specific maximum in all three metrics.}

\label{fig:individual_layer_profiles}
\end{figure}

Under the same protocol described in
Sect.~\ref{sec:experimental_setup}, the outputs of $L_1$, $L_2$,
$\ldots$, and $L_{24}$ are adopted individually to examine the anomaly
information carried by each Hiera block output independently. For comparison, Fig.~\ref{fig:individual_layer_profiles} shows the O4 results
as horizontal dotted lines.

\noindent \emph{\textbf{Layer-Wise Performance Trend.}} 
The layer-wise profiles follow a non-monotonic pattern across the four Hiera
stages. Performance is comparatively low at $L_1$--$L_2$ in Stage~1, becomes
strongest around $L_9$--$L_{11}$ within Stage~3, and declines again at
$L_{22}$--$L_{24}$ in Stage~4. The final outputs show a pronounced reduction
in AUPRO and lower AUROC values than the intermediate Stage~3 outputs. Consequently, neither the earliest high-resolution
outputs nor the deepest outputs provide the strongest individual
representation across all three metrics.

These results address the individual-output component of RQ3. O4 reaches
93.38\% AUPRO, 93.54\% Image AUROC, and 97.97\% Pixel AUROC. These results
exceed the strongest individual-output values by 1.51 percentage points in
AUPRO (91.87\% at $L_{10}$), 0.13 points in Image AUROC (93.41\% at
$L_{11}$), and 0.01 points in Pixel AUROC (97.96\% at $L_9$).
Consequently, no independently evaluated Hiera block output records higher
performance than O4 in any of the three metrics. O4 therefore provides a
practical default under the present dataset and experimental protocol without
requiring post-hoc selection of a different individual output for each
metric.

\subsection{O4 Output Complementarity Diagnostics}
\label{sec:o4_output_complementarity}

The preceding configuration-level and individual-output comparisons support
O4 as a practical default among the examined sparse layer-selection
strategies. Table~\ref{tab:o4_layer_removal} examines the conditional
contribution of its four selected outputs. Four removal configurations are
evaluated, each omitting one output from
$\{L_1,L_6,L_{12},L_{18}\}$ while retaining the other three. These
comparisons therefore assess each output within O4 rather than its
standalone performance.

\begin{table}[!htbp]
\centering
\caption{\textbf{Layer-removal diagnostics for O4 on MVTec AD.} Each variant removes one block output from O4, $\{L_1,L_6,L_{12},L_{18}\}$.  Each entry reports (AUPRO, Image AUROC, Pixel AUROC) in percent. Texture, object, and overall averages are unweighted means over 5, 10, and 15 classes, respectively. Bold red identifies the highest displayed value for each metric within a row, including ties, to two decimal places. Complete O4 attains the highest overall AUPRO and Pixel AUROC, whereas w/o~$L_6$ attains the highest overall Image AUROC.}
\label{tab:o4_layer_removal}
\footnotesize
\setlength{\tabcolsep}{3pt}
\resizebox{\linewidth}{!}{%
\begin{tabular}{@{}lccccc@{}}
\toprule
Class &
\shortstack{O4\\$\{L_1,L_6,L_{12},L_{18}\}$} &
\shortstack{w/o $L_1$\\$\{L_6,L_{12},L_{18}\}$} &
\shortstack{w/o $L_6$\\$\{L_1,L_{12},L_{18}\}$} &
\shortstack{w/o $L_{12}$\\$\{L_1,L_6,L_{18}\}$} &
\shortstack{w/o $L_{18}$\\$\{L_1,L_6,L_{12}\}$} \\
\midrule
carpet
& (97.03, \textcolor{red}{\textbf{100.00}}, 99.29)
& (96.09, \textcolor{red}{\textbf{100.00}}, 99.13)
& (96.23, \textcolor{red}{\textbf{100.00}}, 99.16)
& (\textcolor{red}{\textbf{97.52}}, 99.92, \textcolor{red}{\textbf{99.34}})
& (96.85, 99.80, 99.18) \\

grid
& (92.54, 98.66, 97.52)
& (90.57, \textcolor{red}{\textbf{99.50}}, 96.86)
& (91.17, 99.00, 97.04)
& (\textcolor{red}{\textbf{92.98}}, 98.08, \textcolor{red}{\textbf{97.75}})
& (92.40, 95.24, 97.15) \\

leather
& (99.11, \textcolor{red}{\textbf{100.00}}, 99.71)
& (98.44, \textcolor{red}{\textbf{100.00}}, 99.58)
& (\textcolor{red}{\textbf{99.25}}, \textcolor{red}{\textbf{100.00}}, \textcolor{red}{\textbf{99.74}})
& (99.20, \textcolor{red}{\textbf{100.00}}, 99.70)
& (99.16, \textcolor{red}{\textbf{100.00}}, 99.70) \\

tile
& (94.77, 99.46, 98.46)
& (91.59, \textcolor{red}{\textbf{99.86}}, 97.47)
& (95.15, 99.57, 98.44)
& (\textcolor{red}{\textbf{95.50}}, 99.39, 98.62)
& (95.25, 99.39, \textcolor{red}{\textbf{98.70}}) \\

wood
& (95.94, \textcolor{red}{\textbf{99.65}}, 98.00)
& (93.25, 99.47, 97.07)
& (96.08, 99.47, 97.99)
& (\textcolor{red}{\textbf{96.48}}, \textcolor{red}{\textbf{99.65}}, \textcolor{red}{\textbf{98.31}})
& (96.28, 99.39, 97.98) \\

\textbf{Texture Average}
& \textbf{(95.88, 99.55, 98.59)}
& \textbf{(93.99, \textcolor{red}{99.77}, 98.02)}
& \textbf{(95.58, 99.61, 98.47)}
& \textbf{(\textcolor{red}{96.33}, 99.41, \textcolor{red}{98.74})}
& \textbf{(95.99, 98.76, 98.54)} \\
\midrule

bottle
& (95.60, \textcolor{red}{\textbf{100.00}}, 99.02)
& (94.83, \textcolor{red}{\textbf{100.00}}, 98.91)
& (94.78, \textcolor{red}{\textbf{100.00}}, 98.85)
& (95.86, \textcolor{red}{\textbf{100.00}}, 98.91)
& (\textcolor{red}{\textbf{96.01}}, \textcolor{red}{\textbf{100.00}}, \textcolor{red}{\textbf{99.08}}) \\

cable
& (87.39, \textcolor{red}{\textbf{83.64}}, 96.56)
& (\textcolor{red}{\textbf{91.68}}, 83.13, \textcolor{red}{\textbf{97.58}})
& (85.37, 82.05, 95.36)
& (81.41, 80.57, 95.00)
& (82.01, 80.19, 95.22) \\

capsule
& (94.38, \textcolor{red}{\textbf{92.10}}, 98.58)
& (91.92, 90.31, \textcolor{red}{\textbf{98.74}})
& (\textcolor{red}{\textbf{94.43}}, 91.03, 98.33)
& (94.11, 89.43, 98.11)
& (94.42, 91.18, 98.23) \\

hazelnut
& (97.80, 99.71, 99.01)
& (96.58, 98.61, 98.73)
& (97.85, \textcolor{red}{\textbf{99.75}}, \textcolor{red}{\textbf{99.21}})
& (97.83, 99.39, 98.88)
& (\textcolor{red}{\textbf{98.07}}, 99.68, 98.88) \\

metal\_nut
& (95.38, \textcolor{red}{\textbf{99.85}}, 98.54)
& (92.80, 99.22, 97.75)
& (\textcolor{red}{\textbf{95.47}}, 99.76, 98.19)
& (95.19, 99.76, 98.36)
& (95.19, 99.27, \textcolor{red}{\textbf{98.78}}) \\

pill
& (97.08, 94.93, 98.43)
& (95.79, 93.04, 97.91)
& (\textcolor{red}{\textbf{97.20}}, \textcolor{red}{\textbf{95.23}}, 98.06)
& (97.02, 93.07, 98.40)
& (97.00, 95.06, \textcolor{red}{\textbf{98.74}}) \\

screw
& (91.30, 68.23, 97.88)
& (89.64, \textcolor{red}{\textbf{71.94}}, 97.49)
& (91.60, 71.20, 97.93)
& (91.21, 70.10, 97.84)
& (\textcolor{red}{\textbf{91.73}}, 69.79, \textcolor{red}{\textbf{97.96}}) \\

toothbrush
& (93.97, 91.39, 99.21)
& (91.59, 88.33, 98.93)
& (93.65, \textcolor{red}{\textbf{92.78}}, 99.21)
& (94.15, 92.50, 99.18)
& (\textcolor{red}{\textbf{94.70}}, 91.67, \textcolor{red}{\textbf{99.25}}) \\

transistor
& (73.99, \textcolor{red}{\textbf{85.33}}, 90.91)
& (\textcolor{red}{\textbf{76.17}}, 80.50, \textcolor{red}{\textbf{93.15}})
& (75.47, 84.75, 91.90)
& (70.11, 85.00, 87.63)
& (70.41, 83.79, 88.13) \\

zipper
& (94.43, 90.07, 98.45)
& (92.86, \textcolor{red}{\textbf{90.63}}, 97.96)
& (92.12, \textcolor{red}{\textbf{90.63}}, 97.62)
& (94.36, 88.16, 98.47)
& (\textcolor{red}{\textbf{95.44}}, 89.15, \textcolor{red}{\textbf{98.87}}) \\

\textbf{Object Average}
& \textbf{(\textcolor{red}{92.13}, 90.53, 97.66)}
& \textbf{(91.39, 89.57, \textcolor{red}{97.72})}
& \textbf{(91.79, \textcolor{red}{90.72}, 97.47)}
& \textbf{(91.12, 89.80, 97.08)}
& \textbf{(91.50, 89.98, 97.31)} \\
\midrule

\textbf{Average}
& \textbf{(\textcolor{red}{93.38}, 93.54, \textcolor{red}{97.97})}
& \textbf{(92.25, 92.97, 97.82)}
& \textbf{(93.06, \textcolor{red}{93.68}, 97.80)}
& \textbf{(92.86, 93.00, 97.63)}
& \textbf{(92.99, 92.91, 97.72)} \\
\bottomrule
\end{tabular}%
}
\end{table}

\noindent \emph{\textbf{Aggregate Removal Effects.}}
Complete O4 obtains the highest overall AUPRO and Pixel AUROC, reaching
93.38\% and 97.97\%, respectively. Omitting $L_1$, $L_6$, $L_{12}$, or
$L_{18}$ reduces AUPRO by 1.13, 0.32, 0.52, and 0.39 percentage points,
respectively, and reduces Pixel AUROC by 0.15, 0.17, 0.34, and 0.25 points.
The largest AUPRO reduction therefore follows the removal of $L_1$, whereas
the largest Pixel AUROC reduction follows the removal of $L_{12}$. Image
AUROC follows a different pattern: w/o~$L_6$ reaches 93.68\%, exceeding O4
by 0.14 points, while the other three removal variants remain below O4.

\noindent \emph{\textbf{Class- and Metric-Dependent Effects.}}
The effect of removing an output varies across class groups and evaluation metrics. For the texture classes, w/o~$L_{12}$ attains the highest average AUPRO, and Pixel AUROC reaches 96.33\% and 98.74\%, respectively. However, its object-class averages are 1.01 points lower than O4 in AUPRO and 0.58 points lower in Pixel AUROC. Although complete O4 does not attain the highest AUPRO or Pixel AUROC for any individual class, it attains the highest 15-class average for both metrics. Class-level maxima are distributed across different removal variants, indicating that no omitted output produces consistent improvements across classes and metrics.

\noindent \emph{\textbf{Implication for O4 and RQ3.}}
These results support the conditional complementarity of
$\{L_1,L_6,L_{12},L_{18}\}$ for dataset-level localization: omitting any
one of them lowers both overall AUPRO and Pixel AUROC. However, the increase
in Image AUROC after removing $L_6$ shows that this complementarity does not
extend uniformly to image-level detection. O4 therefore provides the most
balanced aggregate localization performance among the examined variants,
rather than the best result for every individual class or metric. These
findings answer the leave-one-output-out component of RQ3.

\subsection{All-Layer Run-to-Run Robustness}
\label{sec:run_to_run}

The performance of the All-layer layer-selection configuration across
different seeds, $\{0,1,2,5,6,7\}$, is then examined under the same protocol
described in Sect.~\ref{sec:experimental_setup}. Across the six runs, the
experimental protocol is held fixed, and only the random seed changes. The
results, presented as the means across the 15 classes of the MVTec AD
dataset, are reported in Table~\ref{tab:all_layer_six_seed}.
The narrow variation across the six seed-specific runs shows that the
performance of the SAM-flow structure under the All-layer layer-selection
strategy is not the result of an isolated favorable run.

\begin{table}[t]
\centering
\caption{\textbf{Run-to-run robustness of All-layer on MVTec AD.} The 15-class averages for the six evaluated seeds are shown; the largest standard deviation is only 0.045 percentage points, demonstrating 
run-to-run stability across all three metrics.}
\label{tab:all_layer_six_seed}
\small
\setlength{\tabcolsep}{4pt}
\begin{tabular}{@{}lccc@{}}
\toprule
Seed & Image AUROC & Pixel AUROC & AUPRO \\
\midrule
0 & 93.670 & 98.084 & 93.070 \\
1 & 93.643 & 98.076 & 93.058 \\
2 & 93.551 & 98.083 & 93.081 \\
5 & 93.651 & 98.085 & 93.063 \\
6 & 93.639 & 98.078 & 93.055 \\
7 & 93.674 & 98.078 & 93.055 \\
\midrule
Mean $\pm$ std. & $93.638\pm0.045$ & $98.081\pm0.004$ & $93.063\pm0.010$ \\
\bottomrule
\end{tabular}
\end{table}

\section{Conclusion}
\label{sec:conclusion}

This study presents SAM-flow, which connects a frozen SAM~2.1 Hiera-B+ visual
encoder to one conditional normalizing-flow decoder for every selected encoder
output. We compare different layer-selection strategies on the MVTec AD
dataset.

The clearest result is that O4 retains performance close to that of All-layer while using substantially fewer decoder branches and trainable decoder parameters. O4 records higher dataset-level averages than O4F, S4, and S4F across all three metrics. It also exceeds the strongest independently evaluated Hiera block output in AUPRO, Image AUROC, and Pixel AUROC. Furthermore, omitting any of $\{L_1,L_6,L_{12},L_{18}\}$ from O4 lowers its overall AUPRO and Pixel AUROC, supporting the conditional complementarity of these four outputs for localization. Removing $L_6$ nevertheless raises Image AUROC by 0.14 percentage points, indicating that an output's contribution depends on the evaluation metric.

Two comparisons indicate that $f$ does not improve aggregate performance
under the present protocol: O4 records higher averages than O4F across all
three metrics, while S4 records higher averages than S4F. O4 therefore
provides the strongest performance--cost trade-off among the examined
configurations. Compared with All-layer, it achieves 0.31 percentage points
higher AUPRO while remaining within 0.13 and 0.11 points in Image AUROC and
Pixel AUROC, respectively. It also requires four rather than 25 decoder
branches and 88.2\% fewer trainable decoder parameters. Future work will
evaluate additional combinations, seeds, encoders, and industrial datasets.

\noindent \emph{\textbf{Limitations.}} This study does not evaluate every possible output combination. The individual outputs are identified from the MVTec AD results and may differ on another dataset. The O4 removal experiment omits a single output at a time and does not examine interactions among simultaneous removals. Moreover, only All-layer is evaluated across six seeds.

\bibliographystyle{splncs04}
\bibliography{references}

\end{document}